\documentclass[11pt,a4paper]{article}
\usepackage{iftex}
\ifPDFTeX\usepackage[utf8]{inputenc}\usepackage[T1]{fontenc}\fi
\usepackage{newtxtext}
\usepackage[margin=25mm]{geometry}
\usepackage{graphicx,booktabs,tabularx,array,xcolor,fancyvrb,url,placeins,enumitem,microtype}
\setlist{itemsep=1pt,topsep=3pt,parsep=0pt}
\usepackage[font=small,labelfont=bf,labelsep=period]{caption}
\usepackage[colorlinks=true,linkcolor=black,citecolor=black,urlcolor=blue!50!black]{hyperref}
\definecolor{findbg}{HTML}{F3F0FC}
\definecolor{findrule}{HTML}{553BC1}
\newcommand{\finding}[1]{\par\medskip\noindent\fcolorbox{findrule}{findbg}{\parbox{0.955\linewidth}{\small #1}}\par\medskip}
\title{MarketChartBench: Evaluating Complete Numerical Claim\\Extraction from Market Reports}
\author{Oravee Smithiphol\\[2pt]SCB 10X\\[2pt]\texttt{oravee@scb10x.com}\and Tanwa Arpornthip\\[2pt]SCB 10X\\[2pt]\texttt{tanwa@scb10x.com}}
\date{Version 1.0, December 2026}
\begin{document}
\maketitle
\begin{abstract}
Reliable reuse of numerical information from market reports requires keeping the reported value together with its context, such as its measure, unit and period. We introduce MarketChartBench, an open-ended numerical extraction benchmark of 40 pages from venture capital and institutional reports, with 523 human-reviewed reference records. Eight multimodal models extract complete records: value, scale, unit, period, qualifier and claim type. On average, the eight models find 98\% of the reference values, but complete-record F1, which counts an answer only if every field is correct, averages 0.73 (range 0.67 to 0.78). Period errors are the main source of incorrect or incomplete matched answers: 77\% of them have a wrong or missing period. Under the benchmark's scoring categories, unsupported answers are rare. A more detailed period instruction reduced the share of answers with no period for all eight models, but did not consistently improve complete-record recall. Higher API costs were not consistently associated with higher scores. Cloud OCR finds slightly more of the reference values, yet two models given its text returned fewer complete records than when they read the page image. These results separate locating a number from extracting a complete numerical claim, with implications for automated financial and market research workflows.

\end{abstract}

\begin{figure}[!htbp]
\centering
\includegraphics[width=\linewidth]{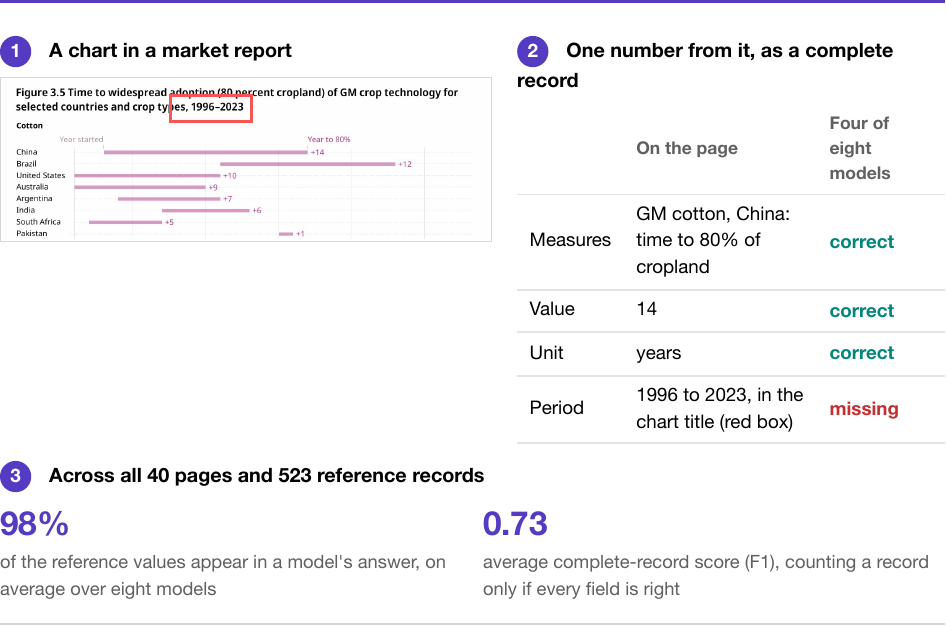}
\caption{\textbf{Value extraction and complete-record extraction on one page.} Chart: WIPO, World Intellectual Property Report, PDF page 67, CC BY 4.0, cropped. This page is a selected example. The two scores are different measures and should not be subtracted.}
\end{figure}

\section{Introduction}

One chart in the World Intellectual Property Report shows how many years 21 combinations of country and crop took to reach wide adoption. All eight models we tested read all 21 numbers. Five of them scored zero on the page. Four left out the period, 1996 to 2023, which is printed in the chart title, and one gave the wrong unit. The models could read the numbers but often did not return their full context. We selected this page to illustrate the difference between recognizing a number and returning a complete record.

This page is an illustrative case, not a typical one. The distinction matters to analysts who reuse numerical information in investment memos, board papers and strategy work. A correctly read value can still be unusable if it is attached to the wrong measure, unit or period, and a reader has no prompt to check it. We therefore ask how reliably multimodal models extract complete numerical claims when the claims to extract are not specified in advance.

We contribute:\par\nopagebreak[4]

\begin{itemize}
\item a test of 40 report pages with 523 reference records, scored on both what a model misses and what it adds;
\item results and costs for eight models, with the date problem examined by a second prompt;
\item a comparison with four document-reading tools, and guidance on when each is the better choice.
\end{itemize}

Our main findings, each shown with its evidence in Section 5 and Section 6, are:\par\nopagebreak[4]

\begin{enumerate}
\item Models recover about 98\% of the reference values on average, but average complete-record F1 is 0.73.
\item Period errors are the main source of incorrect or incomplete matched answers: 77\% involve a wrong or missing period.
\item A more detailed period instruction reduced the share of answers with no period for all eight models but did not consistently improve complete-record recall.
\item Under the benchmark's scoring categories, unsupported answers are far less frequent than matched answers with a wrong or missing field.
\item Higher API costs were not consistently associated with higher extraction scores.
\item Cloud OCR finds more of the reference values; in two models, its text alone gave lower complete-record recall than the page image.
\end{enumerate}

\section{Related work}

\textbf{Charts.} ChartQA~\cite{r1} asks questions about charts. Later sets are harder: CharXiv~\cite{r2} uses charts from scientific papers, ChartMuseum~\cite{r3} reports 93\% for people against 63.0\% for the best model, and ChartQAPro~\cite{r4} widens chart types and questions. FinChart-Bench~\cite{r5} does this for financial charts. These score answers to individual questions. Closer to our task are methods that turn a chart back into its data: DePlot~\cite{r6}, a benchmark for charts without data labels~\cite{r7}, checkpointed reading of engineering plots~\cite{r8}, and a study of long chart digitization that reports precision and recall~\cite{r9}. We do not test estimating unprinted values; we test printed numbers together with their meaning.

\textbf{Documents and finance.} MMLongBench-Doc~\cite{r10} asks questions over long PDFs and FinanceBench~\cite{r11} about publicly traded companies. LEDGER~\cite{r12} includes extracting a fixed set of indicators from annual reports, MultiFinGround~\cite{r13} tests how completely models select financial facts in three languages, and ParseBench~\cite{r14} tests document parsing on enterprise pages. ThaiOCRBench~\cite{r15} covers Thai documents. Our unit is a single report page, and the model is not told which numbers to look for.

MarketChartBench complements these chart-understanding, document-parsing and financial extraction benchmarks by evaluating open-ended extraction of printed numerical claims from individual market-report pages. Instead of questions or a predefined set of indicators, the task requires a model to find the eligible claims and keep their measure, unit, period, qualifier and claim type. The evaluation separates finding a reference value from returning a complete record, and examines how results change with the instruction, the input form and the API cost.

\section{Dataset and task}

\textbf{Task.} A model receives one page image and one prompt and returns a list of records: what is measured, value, upper value for a range, scale, unit, period, qualifier and claim type. It is asked for numbers that state a finding, each claim once, without estimating values that are not printed. Numbers that only describe how data was gathered, such as sample sizes and survey years, are not asked for.

\textbf{Pages.} 40 pages: 20 from venture capital reports (Air Street, ICONIQ, Menlo Ventures, Sapphire, F-Prime; 4 each) and 20 from institutional reports (World Bank, MIT, WIPO, OECD, IEA, BIS, Cambridge Centre for Alternative Finance, ENISA, EPO; 1 to 4 each). Pages were drawn in random order with a fixed seed and kept if they passed rules applied by script or by the drafting model:\par\nopagebreak[4]

\begin{itemize}
\item at least 3 numbers and no more than 30, so dense pages are not covered;
\item a chart or graph on the page;
\item not a reference or end-note page (identified by hand).
\end{itemize}

All 20 venture capital pages print at least 3 values on a chart. Of the institutional pages, 11 do, and 9 carry their numbers in text.

\textbf{Reference records.} Records were drafted by a model outside the evaluation set and reviewed and corrected by one author against the source pages. A period is filled when it is printed with the number or given clearly elsewhere on the page. The key holds 289 records from venture capital pages and 234 from institutional pages.

\section{Evaluation protocol}

\subsection{Models and annotation}

\textbf{Models and settings.} Eight models received the same prompt (Appendix D) and the same JPEG of each page, 1,800 pixels on the longest side, on 14 December 2026, with provider default sampling. The output limit was 16,000 tokens, or 24,000 for Grok 4.7 and Kimi K3.1 Pro. Rules, prompt, model list and labels were fixed before any tested model was run on a test page. 19 of 320 page requests exceeded the 600-second timeout at least once; 18 were answered on a second attempt and one on a third.

\textbf{Annotation and adjudication.} A Mistral model, not under test, drafted labels, decided which reference records each answer is about~\cite{r17} and proposed verdicts for unmatched answers. Code checked every field. One author corrected the labels and reviewed the verdicts. In a hand check of 150 pairs from separate pages before the freeze, all 75 pairs the matching model accepted were correct. Of the 75 closest pairs it rejected, 54 were the same quantity. Answers left unmatched by the model were reviewed by an author, who could link them to a reference record, so missed matches could be recovered; we have no independent check that every one was. The 75 rejected pairs were chosen as the closest, so this is not an overall miss rate.

\textbf{Review and corrections.} An author reviewed, against the page and without seeing which model gave it, each unmatched answer and each answer whose value and period both differed from the records it was about, with a suggested verdict shown. One group of verdicts was rechecked before any score was seen. After scores had been seen, 16 verdicts were corrected from wrong to true, for claims that a chart on the page supports. Appendix A gives the scores without these changes.

\subsection{Matching criteria}

The matching model decides which reference record an answer is about, using the description of what is measured, the value and the period. Each reference record can be matched by one answer. A match is correct when all of these agree: value and scale (for a range both ends must agree; a fall may be signed or described; a fraction written in words accepts usual roundings), unit (common aliases; bare numbers, ratios and index points are equal), period (more detail inside the same period is accepted), qualifier (exact, approximate, more than, less than) and claim type (actual or forecast). The description of what is measured is not compared word for word. Appendix F gives accepted and rejected examples for each rule.

\textbf{Period.} The period is the time a number refers to, as the page states it: a year, half-year, quarter, month or day (for example 2026-10-02), or a span such as 1996 to 2023. The key holds the period the page gives for that claim, and sometimes an accepted alternative. When a chart states one window for all its numbers, that window is the period of each. A duration such as 14 years is the value, not the period. We required the period to be stated on the page and tied to the claim, wherever it appears. Answers with a more detailed period inside the labeled one are accepted, and a blank is accepted only where the key has no period.

\subsection{Evaluation metrics}

A \emph{complete record} is an answer in which the value, scale, unit, period, qualifier and claim type all match one reference record. On each page, answers and reference records are counted as follows:\par\nopagebreak[4]

\begin{itemize}
\item \textbf{True positive (TP):} an answer that is a complete record.
\item \textbf{False positive (FP):} any other answer, for example one with a wrong or missing field.
\item \textbf{False negative (FN):} a reference record that no answer gets completely right.
\end{itemize}

Three kinds of extra answer are ignored: a repeat of a matched claim, a reasonable reading of an unprinted chart value, and a statement true to the page but not in the key. We report four metrics:\par\nopagebreak[4]

\begin{itemize}
\item \textbf{Precision}, TP / (TP + FP): the share of a model's answers that are correct.
\item \textbf{Recall}, TP / (TP + FN): the share of reference records that the model returns correctly.
\item \textbf{F1}, 2TP / (2TP + FP + FN): the harmonic mean of precision and recall, high only when both are high.
\item \textbf{Value recall:} the share of reference records whose value and scale appear in any answer on the page, ignoring every other field.
\end{itemize}

For example, a page has 10 reference records and a model returns 9 answers. Seven are complete records and two have no period. Then TP = 7, FP = 2 and FN = 3, so precision is 7/9 = 0.78, recall is 7/10 = 0.70 and F1 is 14/19 = 0.74.

The headline score, \emph{complete-record F1}, is F1 computed on each page and averaged over the 40 pages, so each page counts equally. Precision, recall and value recall are pooled over all records, so dense pages count more. Value recall can credit a value that belongs to a different claim, so it should not be subtracted from F1.

\textbf{Uncertainty.} Intervals come from resampling pages within each report. They describe these reports, not every market report, and are not corrected for comparing several models with whichever scored highest.

\section{Results}

\subsection{Overall performance}

\finding{\textbf{Finding 1.} The eight models find 98\% of the reference values on average (range 97.5\% to 98.7\%), but average complete-record F1 is 0.73 (range 0.67 to 0.78) (Table 1).}

Table 1 reports four scores for each model, from the easiest to read to the headline. We use Grok 4.7, the top row, as the example; the full definitions are in Section 4.3.

\begin{itemize}
\item \textbf{Value recall} asks only whether the number was found. 98.3\% of the 523 reference values appear somewhere in Grok 4.7's answers for their page.
\item \textbf{Recall} asks whether all required record attributes were returned correctly: value, unit, period, qualifier and claim type. Grok 4.7 returned 425 of the 523 reference records completely right, which is 0.813.
\item \textbf{Precision} asks how many of the model's answers were completely right. It is 0.827 for Grok 4.7: 425 of the 514 answers that were scored.
\item \textbf{Complete-record F1} combines recall and precision into one score per page, then averages over the 40 pages. It is the headline score, 0.776 for Grok 4.7.
\end{itemize}

The gap between value recall and recall is the subject of the rest of this section. Much of it is numbers that a model found but returned with a missing or wrong field, most often the period (Section 5.2).

\begin{table}[!htbp]
\centering
\small
\caption{Scores on the 40 pages. Value recall checks the value only; the other three columns count complete records. Recall and precision are pooled over all records, and F1 is averaged over pages, so F1 is not calculated from the two columns beside it.}
\begin{tabularx}{\linewidth}{lrrr>{\raggedleft\arraybackslash}X}
\toprule
\textbf{Model} & \textbf{Value recall} & \textbf{Recall} & \textbf{Precision} & \textbf{Complete-record F1} \\
\midrule
Grok 4.7 & 98.3\% & 0.813 & 0.827 & 0.776 \\
GPT-6 Luna & 97.9\% & 0.772 & 0.795 & 0.757 \\
Claude Haiku 5.5 & 97.7\% & 0.753 & 0.771 & 0.744 \\
Kimi K3.1 Pro & 97.7\% & 0.786 & 0.807 & 0.735 \\
GPT-6.2 Sol & 97.5\% & 0.774 & 0.800 & 0.728 \\
Claude Sonnet 5.5 & 98.7\% & 0.759 & 0.771 & 0.721 \\
Claude Opus 5.5 & 97.7\% & 0.748 & 0.774 & 0.716 \\
DeepSeek V4.1 Flash & 97.7\% & 0.694 & 0.688 & 0.670 \\
\bottomrule
\end{tabularx}
\end{table}

\begin{figure}[!htbp]
\centering
\includegraphics[width=\linewidth]{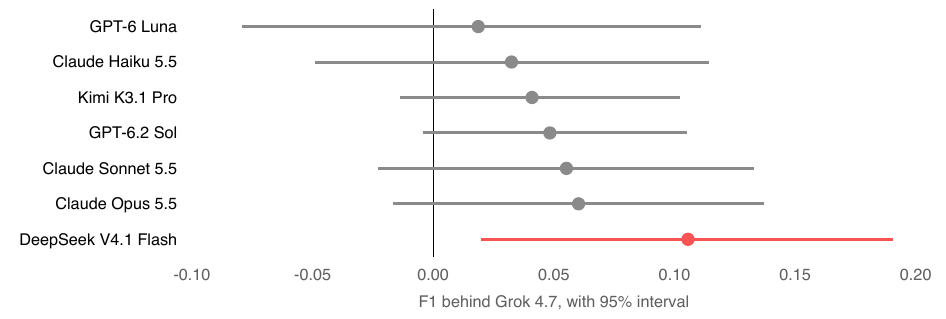}
\caption{\textbf{Difference in F1 from the highest-scoring model.} Six of the seven comparisons are uncertain. Gray intervals include zero, which does not show that two models are equal. Coral excludes zero.}
\end{figure}

\subsection{Errors by field}

\finding{\textbf{Finding 2.} Period errors are the main source of incorrect or incomplete matched answers: of the answers that match a reference record but have a wrong or missing field, 77\% have a wrong or missing period, and most of those have none (Figure 3). A period should be checked against the page before a number is reused.}

\begin{figure}[!htbp]
\centering
\includegraphics[width=\linewidth]{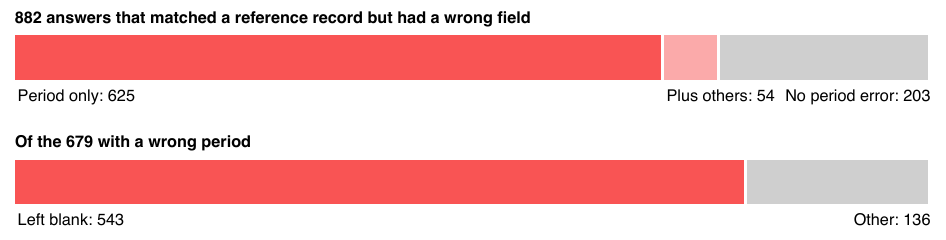}
\caption{\textbf{Field errors in answers matched to a reference record.} Seven in ten such answers fail on the period alone. Counts are answers pooled across the eight models, not distinct reference records.}
\end{figure}

The prompt asked models to take the period from the number itself or from an axis, column header, legend or chart title. It did not name source lines, footnotes or running text, and several pages give the date only there. The evaluation requires the period to be stated on the page and tied to the claim, wherever it appears. We ran two further checks, both added after the results were known and neither replacing the official score. We rescored the saved answers without requiring the period (Figure 4), and we reran the models with a more detailed period instruction (Section 5.3).

\begin{figure}[!htbp]
\centering
\includegraphics[width=\linewidth]{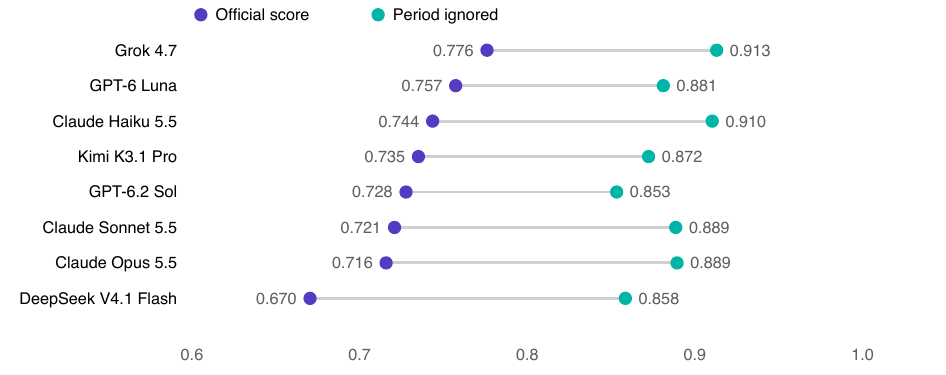}
\caption{\textbf{Complete-record F1 with and without the period requirement.} Scores rise when the period is not required. The same saved answers scored twice. This is not a better extraction run, and the order of models changes. The axis starts at 0.6.}
\end{figure}

\subsection{Effect of a more detailed period instruction}

\finding{\textbf{Finding 3.} A more detailed period instruction reduced the share of answers with no period for every model, by 6 to 19 percentage points (unrounded rates). Complete-record recall changed by less than 0.05 for seven of eight models, about as much as between two runs of the same prompt (Tables 2 and 3).}

We repeated the run with the period line replaced by a more detailed one (Appendix D), naming chart titles, axes, legends, column headers, captions, footnotes, source lines and running text. The comparison uses only pages that returned in both runs, because some calls timed out. Scoring was automatic, without human adjudication. Table 2 reports three measures, each as original prompt to detailed prompt:\par\nopagebreak[4]

\begin{itemize}
\item \textbf{Answers with no period:} the share of a model's answers whose period is blank.
\item \textbf{Period accuracy:} among reference records whose other fields were right, the share that also had the right period.
\item \textbf{Complete-record recall:} the share of reference records returned completely right, on the pages completed in both runs (32 to 40 pages, depending on the model).
\end{itemize}

The last column is the change in complete-record recall. For Grok 4.7, answers with no period fell from 29\% to 21\% and complete-record recall rose from 0.830 to 0.877, a change of +0.047.

\begin{table}[!htbp]
\centering
\footnotesize
\caption{Original prompt compared with the detailed period prompt, on pages completed in both runs. Each cell reads original to detailed.}
\begin{tabularx}{\linewidth}{lr>{\raggedleft\arraybackslash}X>{\raggedleft\arraybackslash}X>{\raggedleft\arraybackslash}Xr}
\toprule
\textbf{Model} & \textbf{Pages} & \textbf{Answers with no period} & \textbf{Period accuracy} & \textbf{Complete-record recall} & \textbf{Change} \\
\midrule
Grok 4.7 & 32 & 29\% to 21\% & 0.877 to 0.937 & 0.830 to 0.877 & +0.047 \\
GPT-6 Luna & 35 & 35\% to 18\% & 0.853 to 0.938 & 0.775 to 0.862 & +0.087 \\
Claude Haiku 5.5 & 39 & 39\% to 28\% & 0.809 to 0.835 & 0.745 to 0.749 & +0.004 \\
Kimi K3.1 Pro & 38 & 21\% to 14\% & 0.903 to 0.852 & 0.817 to 0.778 & -0.039 \\
GPT-6.2 Sol & 35 & 39\% to 21\% & 0.840 to 0.845 & 0.742 to 0.744 & +0.002 \\
Claude Sonnet 5.5 & 39 & 36\% to 18\% & 0.812 to 0.810 & 0.758 to 0.752 & -0.006 \\
Claude Opus 5.5 & 38 & 37\% to 20\% & 0.807 to 0.850 & 0.748 to 0.788 & +0.040 \\
DeepSeek V4.1 Flash & 40 & 36\% to 30\% & 0.794 to 0.796 & 0.694 to 0.686 & -0.008 \\
\bottomrule
\end{tabularx}
\end{table}

\begin{figure}[!htbp]
\centering
\includegraphics[width=\linewidth]{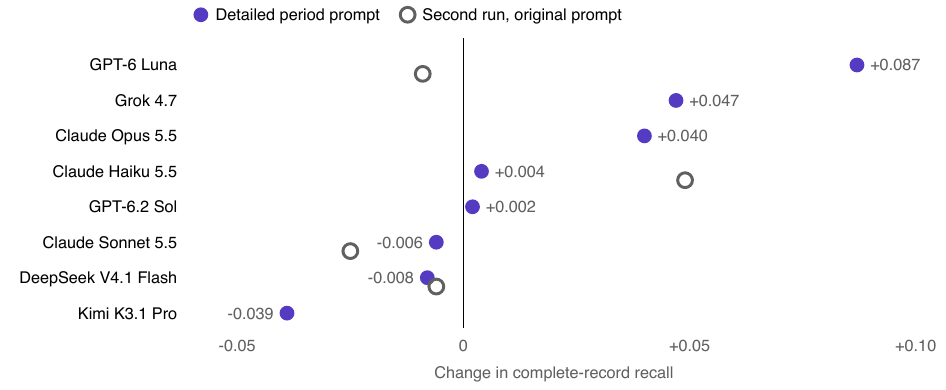}
\caption{\textbf{Change in complete-record recall under the detailed period prompt and in a repeat run.} Changes are mixed. Repeat runs of the original prompt also varied. The two comparisons use different sets of paired completed pages and are descriptive. Automatic scoring, without human adjudication.}
\end{figure}

The detailed instruction reduced the share of answers with no period for every model, by 6 to 19 percentage points, computed from unrounded rates (the rounded rates in Table 2 differ by 6 to 18). A smaller share of blank periods is not itself evidence of accuracy, because some reference records legitimately have no period and a filled period may be wrong. Period accuracy rose clearly for GPT-6 Luna, Grok 4.7 and Claude Opus 5.5, modestly for Claude Haiku 5.5, and was flat or lower for the other four. Complete-record recall changed by less than 0.05 for seven of eight models. These measures do not separate a model recovering a period from a model getting other fields wrong in the same run. Four models were also run twice with the original prompt, on different sets of completed pages, which makes this comparison descriptive only (Table 3).

\begin{table}[!htbp]
\centering
\small
\caption{Complete-record recall in two runs of the original prompt.}
\begin{tabularx}{\linewidth}{lrrrr}
\toprule
\textbf{Model} & \textbf{Pages} & \textbf{First run} & \textbf{Second run} & \textbf{Change} \\
\midrule
GPT-6 Luna & 37 & 0.763 & 0.754 & -0.009 \\
Claude Haiku 5.5 & 39 & 0.752 & 0.801 & +0.049 \\
DeepSeek V4.1 Flash & 40 & 0.694 & 0.688 & -0.006 \\
Claude Sonnet 5.5 & 39 & 0.751 & 0.726 & -0.025 \\
\bottomrule
\end{tabularx}
\end{table}

The changes from the detailed instruction are of a similar size to those between two runs of the same prompt. This test covers one rewording, so we cannot conclude how much other prompts could recover.

\subsection{Breakdown of answers}

\finding{\textbf{Finding 4.} Under the benchmark's scoring categories, unsupported answers are far less frequent than matched answers with a wrong or missing field: 19 against 882 across the eight models, 1 to 7 per model (Table 4). This is not a general hallucination rate.}

Table 4 sorts each model's answers into the groups defined in Section 4.3. For Grok 4.7, 425 of its 530 answers were correct, 86 had a wrong or missing field, 3 were unsupported and 15 were true to the page but not in the key. 98 of the 523 reference records were not returned completely correctly.

\begin{table}[!htbp]
\centering
\scriptsize\setlength{\tabcolsep}{3pt}
\caption{Counts over the 40 pages. Every answer falls in exactly one of the eight columns from Correct to Unreadable, so each row sums to its number of answers. Correct answers are true positives. Wrong or missing field, unsupported and unreadable answers are false positives. Unlabeled (true to the page but not in the key), estimate (an unprinted chart value) and repeat are ignored. Missed is the number of reference records not returned completely correctly (false negatives) and is not part of the sum.}
\begin{tabularx}{\linewidth}{lrrrrrrrrr}
\toprule
\textbf{Model} & \textbf{Answers} & \textbf{Correct} & \textbf{Wrong field} & \textbf{Unsupported} & \textbf{Unlabeled} & \textbf{Estimate} & \textbf{Repeat} & \textbf{Unreadable} & \textbf{Missed} \\
\midrule
Grok 4.7 & 530 & 425 & 86 & 3 & 15 & 0 & 1 & 0 & 98 \\
GPT-6 Luna & 523 & 404 & 101 & 3 & 12 & 1 & 2 & 0 & 119 \\
Claude Haiku 5.5 & 519 & 394 & 116 & 1 & 7 & 1 & 0 & 0 & 129 \\
Kimi K3.1 Pro & 526 & 411 & 97 & 1 & 14 & 1 & 2 & 0 & 112 \\
GPT-6.2 Sol & 524 & 405 & 99 & 2 & 15 & 1 & 2 & 0 & 118 \\
Claude Sonnet 5.5 & 525 & 397 & 116 & 1 & 7 & 1 & 2 & 1 & 126 \\
Claude Opus 5.5 & 517 & 391 & 113 & 1 & 9 & 1 & 2 & 0 & 132 \\
DeepSeek V4.1 Flash & 582 & 363 & 154 & 7 & 8 & 44 & 2 & 4 & 160 \\
All eight models & 4,246 & 3,190 & 882 & 19 & 87 & 50 & 13 & 5 & 994 \\
\bottomrule
\end{tabularx}
\end{table}

Across the eight models, 19 outputs were classified as unsupported and 882 matched outputs had a wrong or missing field. Incorrect or incomplete matched records were therefore far more frequent than unsupported outputs. This does not estimate a general hallucination rate: a wrong value, period or association is also a factual error, and a reference record not returned completely correct is not necessarily an omitted number. A missing date is usually less dangerous than a confidently wrong one, but neither record is ready to quote. DeepSeek V4.1 Flash read 44 values off charts despite being told not to. Counting every extra answer, not only those 44, lowers its score from 0.670 to 0.637 (Appendix A). Repeats (0 to 2 per model) are ignored and unreadable records (0 to 4) count as wrong.

\subsection{Cost and latency}

\finding{\textbf{Finding 5.} Higher API costs were not consistently associated with higher extraction scores. The highest-scoring model, Grok 4.7, costs \$28.33 per 1,000 pages, and GPT-6 Luna scores 0.757 at \$0.93 (Figure 6, Table 5).}

\begin{figure}[!htbp]
\centering
\includegraphics[width=\linewidth]{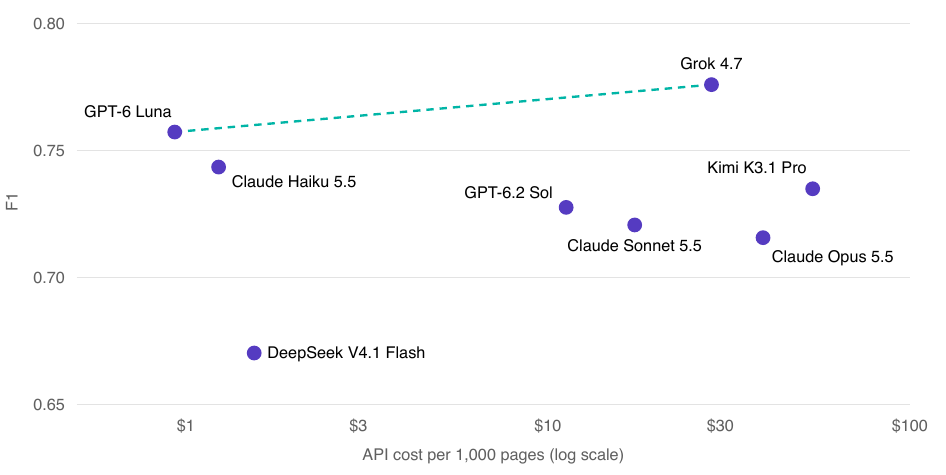}
\caption{\textbf{Complete-record F1 against API cost.} The dashed line joins the models that no cheaper model beats. It ignores speed and uncertainty. The vertical axis starts at 0.65.}
\end{figure}

\begin{table}[!htbp]
\centering
\small
\caption{Cost, speed and retries by model, ordered by cost.}
\begin{tabularx}{\linewidth}{lr>{\raggedleft\arraybackslash}X>{\raggedleft\arraybackslash}X>{\raggedright\arraybackslash}X}
\toprule
\textbf{Model} & \textbf{F1} & \textbf{API cost per 1,000 pages} & \textbf{Median seconds per page} & \textbf{Calls exceeding the timeout} \\
\midrule
GPT-6 Luna & 0.757 & \$0.93 & 19 & 3 of 40 \\
Claude Haiku 5.5 & 0.744 & \$1.23 & 8 & 1 of 40 \\
DeepSeek V4.1 Flash & 0.670 & \$1.55 & 4 & 1 of 40 \\
GPT-6.2 Sol & 0.728 & \$11.23 & 8 & 1 of 40 \\
Claude Sonnet 5.5 & 0.721 & \$17.38 & 7 & 2 of 40 \\
Grok 4.7 & 0.776 & \$28.33 & 114 & 7 of 40 \\
Claude Opus 5.5 & 0.716 & \$39.30 & 11 & 2 of 40 \\
Kimi K3.1 Pro & 0.735 & \$53.90 & 16 & 2 of 40 \\
\bottomrule
\end{tabularx}
\end{table}

Costs are list prices in December 2026 times tokens used, for successful calls only, scaled from our 40 pages. They are API costs, not the cost of a finished, checked record, which also needs a person's time. The most expensive model costs 58 times the cheapest. The difference between the highest-scoring model and two inexpensive ones is within the uncertainty of this test. This does not show that they are equally accurate.

\subsection{Case study: a period given in the chart title}

\begin{figure}[!htbp]
\centering
\includegraphics[width=\linewidth]{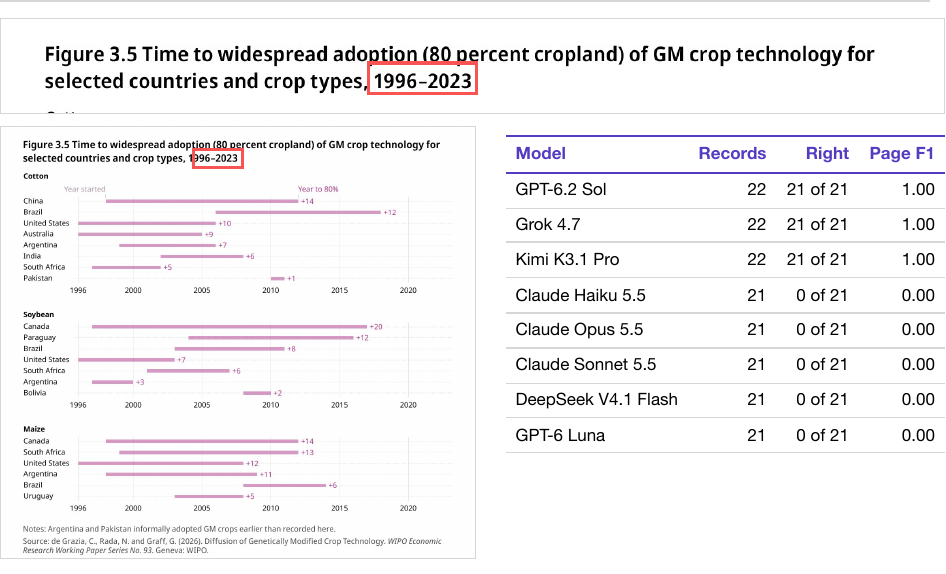}
\caption{\textbf{A date in the chart title.} All eight models read all 21 numbers. Five scored zero on the page. Four of them left out the period, 1996 to 2023, which is printed in the figure title. DeepSeek gave the period but called the unit a count, not years. WIPO, World Intellectual Property Report, PDF page 67. CC BY 4.0. Cropped.}
\end{figure}

Appendix C shows two more cases.

\section{Comparison with OCR tools}

\finding{\textbf{Finding 6.} Cloud OCR finds slightly more reference values than the models (99.4\% and 99.0\%, against up to 98.7\%). In two tested models, its text alone gave lower complete-record recall than the page image (Table 6, Figure 8).}

The four tools return page text, not records, so we compare one thing only: the share of the 523 reference values that appear in the output.

\begin{table}[!htbp]
\centering
\small
\caption{Value recall of OCR tools and of the eight models on the same pages.}
\begin{tabularx}{\linewidth}{>{\raggedright\arraybackslash}Xr>{\raggedright\arraybackslash}X}
\toprule
\textbf{System} & \textbf{Value recall} & \textbf{Price per 1,000 pages} \\
\midrule
Azure Document Intelligence (layout) & 99.4\% & \$10 \\
Mistral OCR 4, with chart reading & 99.0\% & \$5 \\
Eight models & 97.5\% to 98.7\% & \$0.93 to \$53.90 \\
PaddleOCR-VL & 90.2\% & no fee; own hardware \\
Tesseract & 75.1\% & no fee; own hardware \\
\bottomrule
\end{tabularx}
\end{table}

We also gave two inexpensive models the Azure OCR text in place of the image. The text was Azure's markdown output in reading order, with tables where it detected them and no positions, and the models saw only that text with the same instructions. Both were scored with the same automatic procedure on the same 40 pages, without human adjudication; for the page-image baseline, recall under this procedure equals the official recall in Table 1.

\begin{figure}[!htbp]
\centering
\includegraphics[width=\linewidth]{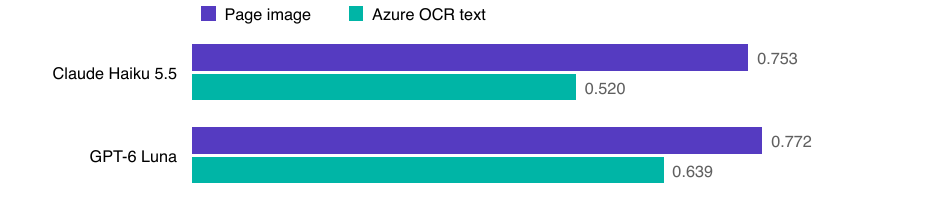}
\caption{\textbf{Complete-record recall from page images and from OCR text.} Both models did worse from OCR text. Recall is measured on the 40 pages, automatic scoring, without human adjudication. One OCR-to-text setup. Bars start at zero.}
\end{figure}

The decline is consistent with the loss of the positions that tie numbers to their labels when a page is reduced to text. This was one OCR-to-text setup, not every layout-aware pipeline.

\begin{table}[!htbp]
\centering
\small
\caption{Suggested starting points, based on this test only.}
\begin{tabularx}{\linewidth}{>{\raggedright\arraybackslash}X>{\raggedright\arraybackslash}X>{\raggedright\arraybackslash}X}
\toprule
\textbf{If you need} & \textbf{Start with} & \textbf{Why, within this test} \\
\midrule
Figures to quote, with what they measure and when & An inexpensive multimodal model, then check each period against the page & Returns records; about \$1 per 1,000 pages \\
All the text of a page, for search or indexing & Cloud OCR & Slightly higher value recall, and keeps text the models were not asked for \\
Pages that must not leave your machines & PaddleOCR-VL or Tesseract & Runs locally, with more numbers missed; PaddleOCR-VL took about 3 minutes a page on a laptop \\
Values drawn without printed numbers & Manual checking & We did not test the accuracy of chart estimates \\
\bottomrule
\end{tabularx}
\end{table}

\section{Limitations}

The benchmark covers 40 chart-containing pages from venture capital and institutional reports and excludes very dense pages. One author reviewed the AI-assisted labels and verdicts, so there is no agreement measure between independent people. The reference set is not complete: at least 8 eligible values were found outside it, and 3 of the 523 records keep only the upper value of a range. Adding the eight known unlabeled values, under the optimistic assumption described in Appendix A, changed no F1 score by more than 0.004, and correcting the three range records changed none by more than 0.002. These figures cover the known cases only, and the effect of all missing labels could be larger. The prompt did not name every place where periods appear, and the detailed prompt we tested was written after seeing the test results. Because the source reports are public, prior exposure during model training cannot be ruled out; the benchmark measures extraction from the supplied page image, not that the material was unseen. Results describe these pages, models and settings, not general document understanding or what the models could do with other prompts.

\section{Conclusion}

On the evaluated pages, multimodal models recover nearly all reference values, but substantially lower complete-record scores show how hard it is to associate numbers with their context. Under the benchmark's scoring categories, incorrect or incomplete matched records were more frequent than unsupported answers. A more detailed period instruction reduced the share of answers with no period without consistently improving complete-record recall, and higher API costs were not consistently associated with higher scores.

For practitioners, these findings favor testing models on their own documents, starting with cost-efficient options, and verifying contextual information such as the period before reusing a number. MarketChartBench provides a framework for evaluating the distinction between locating a number and extracting a complete numerical claim reliably.

\section*{Data and code availability}

Prompts, scoring code and the scores behind every table are kept in the project repository with a hash of each frozen file. A public release of the labels, outputs and code is planned; until then they are available from the authors. Page images in this paper come only from reports licensed for reuse under Creative Commons terms.

\section*{Use of AI tools}

AI assistants, mainly Claude (Anthropic) and also Codex (OpenAI), were used to support software development, drafting and methodological review. Reference labels and verdicts were AI-assisted by a Mistral model, which was not among the eight tested, and reviewed by one author. Some of the assistants used were provided by vendors whose models were also tested (Anthropic and OpenAI). The authors take responsibility for the methodology, results and published content.

\section*{Funding and competing interests}

This work received no external funding. Both authors are employees of SCB 10X. The authors declare no competing interests.

\section*{How to cite}

Smithiphol, O. and Arpornthip, T. (2026). MarketChartBench: Evaluating Complete Numerical Claim Extraction from Market Reports. Version 1.0. SCB 10X.

\FloatBarrier
\appendix

\FloatBarrier
\section{Robustness checks}

\begin{table}[!htbp]
\centering
\footnotesize
\caption{Complete-record F1 under alternative scoring choices. Apart from the first column, none is the official score.}
\begin{tabularx}{\linewidth}{lr>{\raggedleft\arraybackslash}X>{\raggedleft\arraybackslash}X>{\raggedleft\arraybackslash}X>{\raggedleft\arraybackslash}X>{\raggedleft\arraybackslash}X}
\toprule
\textbf{Model} & \textbf{Official} & \textbf{Pooled records (micro F1)} & \textbf{Every extra answer counted} & \textbf{Before the first recheck} & \textbf{Before the 16 corrections} & \textbf{Known unlabeled values added (optimistic)} \\
\midrule
Grok 4.7 & 0.776 & 0.820 & 0.760 & 0.767 & 0.772 & 0.777 \\
GPT-6 Luna & 0.757 & 0.784 & 0.743 & 0.749 & 0.754 & 0.756 \\
Claude Haiku 5.5 & 0.744 & 0.762 & 0.736 & 0.738 & 0.744 & 0.745 \\
Kimi K3.1 Pro & 0.735 & 0.797 & 0.719 & 0.727 & 0.731 & 0.736 \\
GPT-6.2 Sol & 0.728 & 0.787 & 0.711 & 0.719 & 0.724 & 0.730 \\
Claude Sonnet 5.5 & 0.721 & 0.765 & 0.710 & 0.716 & 0.721 & 0.722 \\
Claude Opus 5.5 & 0.716 & 0.761 & 0.703 & 0.710 & 0.716 & 0.716 \\
DeepSeek V4.1 Flash & 0.670 & 0.691 & 0.637 & 0.665 & 0.670 & 0.674 \\
\bottomrule
\end{tabularx}
\end{table}

``Every extra answer counted'' is a stricter variant: besides the answers the main score treats as wrong, it counts repeats, chart estimates and answers that are true but not in the key as false positives. The main score measures extraction of eligible claims under the stated scope; this variant measures compliance with the requested set of answers. ``Known unlabeled values added'' counts each of the 8 values found outside the key as a reference record, correct for any model that returned it. Other fields of those answers were not checked, so this is an optimistic scenario rather than a corrected key. The 8 are the ones found during review, not a complete list. Correcting the three range records changes no score by more than 0.002.

\FloatBarrier
\section{Results by source and position}

\begin{table}[!htbp]
\centering
\small
\caption{F1 by source of the report, and complete-record recall by where the number appears on the page.}
\begin{tabularx}{\linewidth}{l>{\raggedleft\arraybackslash}X>{\raggedleft\arraybackslash}X>{\raggedleft\arraybackslash}X>{\raggedleft\arraybackslash}X}
\toprule
\textbf{Model} & \textbf{F1, venture capital} & \textbf{F1, institutional} & \textbf{Recall, chart} & \textbf{Recall, sentence} \\
\midrule
Grok 4.7 & 0.783 & 0.769 & 0.865 & 0.679 \\
GPT-6 Luna & 0.741 & 0.774 & 0.784 & 0.724 \\
Claude Haiku 5.5 & 0.707 & 0.780 & 0.770 & 0.692 \\
Kimi K3.1 Pro & 0.723 & 0.747 & 0.819 & 0.692 \\
GPT-6.2 Sol & 0.734 & 0.722 & 0.833 & 0.622 \\
Claude Sonnet 5.5 & 0.711 & 0.730 & 0.759 & 0.737 \\
Claude Opus 5.5 & 0.714 & 0.718 & 0.753 & 0.712 \\
DeepSeek V4.1 Flash & 0.622 & 0.719 & 0.704 & 0.654 \\
\bottomrule
\end{tabularx}
\end{table}

Recall by position uses 348 records on charts and 156 in sentences. The table and call-out groups are too small to report.

\FloatBarrier
\section{Additional examples}

\begin{figure}[!htbp]
\centering
\includegraphics[width=\linewidth]{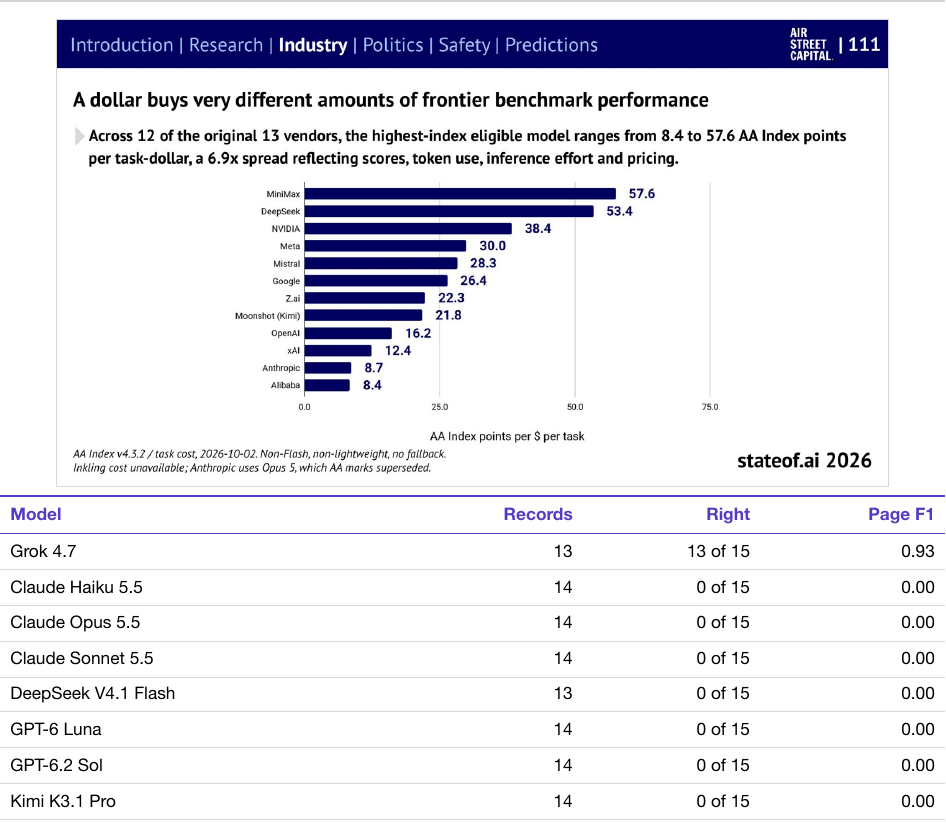}
\caption{\textbf{A date in a footnote.} Only Grok 4.7 gave the date, 2 October 2026, which is printed in small type under the chart. The prompt did not name footnotes as a place to look. Air Street Capital, State of AI Report 2026, PDF page 112. CC BY 4.0. Resized.}
\end{figure}

\begin{figure}[!htbp]
\centering
\includegraphics[width=\linewidth]{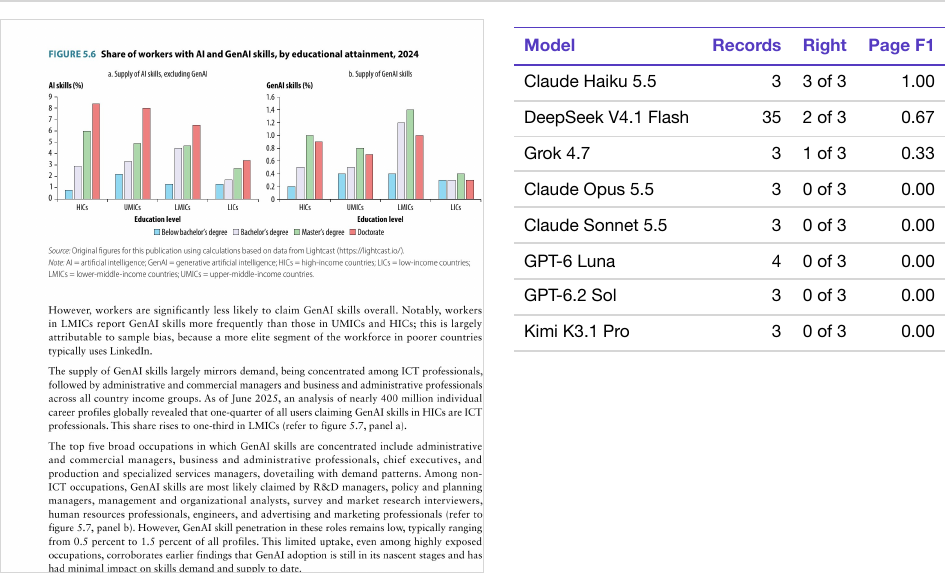}
\caption{\textbf{Reading bars that carry no numbers.} The key holds only the 3 numbers printed in the text. The prompt said not to estimate values from bars. DeepSeek returned 35 records, 32 of them read off the chart. The other models returned 3 or 4. World Bank, Digital Progress and Trends Report 2025, PDF page 106. CC BY 3.0 IGO. Cropped.}
\end{figure}

\FloatBarrier
\section{Prompts}

The original prompt:

\begin{samepage}
\begin{Verbatim}[fontsize=\scriptsize,xleftmargin=3mm]
The image is one page of a market report. List the numbers the page prints that state a finding.

What to list
- Every printed number that measures something about the page's subject: percentages, money,
  counts, rates, ratios, multiples, scores, in charts, tables and running text. Include forecasts
  and targets, a printed zero that is a result, and fractions written in words ("one-third" is
  value 33, unit percent).
- List each claim once, even if the page states it several times. The same value about two
  different things is two records.
- A range such as "$5-7B" is one record.

What to leave out
- Numbers that only describe how the information was gathered: sample sizes ("n = 1,200"), numbers
   of respondents, firms or countries covered, survey years.
- Cut-offs that only say what was selected ("drawdowns exceeding 20%"). In general, if removing a
  number would not change what the page finds, leave it out.
- Page, section, figure and footnote numbers; axis ticks and gridline values; dates that only
  label something; product and version names; numbers inside logos or decoration.
- Numbers that are not printed. Do not estimate a value from the height of a bar or the position
  of a point, and do not calculate new numbers.

Fields of each record
- what: short description of what is measured, and of whom. Say if it rose or fell.
- value: digits only, as printed. value_high: top of a range, otherwise "".
- scale: "", "thousand", "million", "billion" or "trillion". Check headers, axes and footnotes.
- unit: "percent", "percentage_points", "USD" or another currency code, "count", the physical
  unit, "x" only for "N times", or "none" for a bare ratio, score, index or exponent.
- period: "2025", "2025-Q3", "2025-07", "FY2025", "FY2025-Q3", or a span "2027-2030". Take it from
   the number itself or from an axis, column header, legend or chart title on this page. Use "" if
   the page gives none or says only "today" or "recently". Never take it from the report's title
  or publication date.
- qualifier: "exact", "approx", "more_than" or "less_than".
- claim_type: "forecast" for estimates of the future, projections and targets (such as "2026E"),
  otherwise "actual".

Answer with JSON only:
{"records": [{"what": "", "value": "", "value_high": "", "scale": "", "unit": "", "period": "",
  "qualifier": "exact", "claim_type": "actual"}]}
\end{Verbatim}
\end{samepage}

The detailed period prompt replaces only the line about the period, with:

\begin{samepage}
\begin{Verbatim}[fontsize=\scriptsize,xleftmargin=3mm]
- period: "2025", "2025-Q3", "2025-07", "FY2025", "FY2025-Q3", or a span "2027-2030". For each
  claim, examine the entire page for time context explicitly tied to it, including chart titles,
  axes, legends, column headers, captions, footnotes, source lines and surrounding prose. Never
  use the report's publication date or an unrelated date. If the period cannot be established from
   the page, use "".
\end{Verbatim}
\end{samepage}

\clearpage
\section{Source pages}

Numbers are PDF page numbers. Full report titles, editions, links and file hashes will be published with the source manifest in the public release.

\begin{table}[!htbp]
\centering
\small
\caption{Pages used, by source.}
\begin{tabularx}{\linewidth}{>{\raggedright\arraybackslash}Xr}
\toprule
\textbf{Source} & \textbf{Pages} \\
\midrule
Air Street, State of AI Report 2026 & 94, 102, 112, 123 \\
ICONIQ & 10, 19, 30, 40 \\
Menlo Ventures & 2, 7, 22, 26 \\
Sapphire & 32, 35, 43, 55 \\
F-Prime & 3, 4, 6, 12 \\
World Bank, Digital Progress and Trends Report 2025 & 54, 83, 96, 106 \\
MIT, Quantum Index Report 2026 & 133, 134, 177 \\
WIPO, World Intellectual Property Report & 46, 67, 102 \\
OECD, Venture capital investments in AI through 2025 & 7, 8 \\
IEA & 13, 210 \\
BIS & 29, 63 \\
Cambridge Centre for Alternative Finance & 56, 103 \\
ENISA & 13 \\
EPO & 54 \\
\bottomrule
\end{tabularx}
\end{table}

\clearpage
\section{Matching rules with examples}

\begin{table}[!htbp]
\centering
\small
\caption{Examples of the matching rules. Each case was run through the scoring code with the reference record shown, and the result is the one listed. Examples use made-up measures.}
\begin{tabularx}{\linewidth}{l>{\raggedright\arraybackslash}X>{\raggedright\arraybackslash}X>{\raggedright\arraybackslash}X}
\toprule
\textbf{Rule} & \textbf{Reference record} & \textbf{Answer} & \textbf{Result} \\
\midrule
Value & 33.33 & 33, 33.3 or 33.33 & Accepted \\
Value & 33.33 & 34, 33.4 or 30 & Rejected \\
Value & 33.33 printed as 33.33\% & 33 & Rejected: printed digits stay exact \\
Scale & 973 million & 973000000 & Accepted \\
Scale & 61 million & 61, scale left out & Rejected: value field wrong \\
Direction & -32, ``drawdown'' & 32 described as ``fell'' & Accepted \\
Direction & -32, ``drawdown'' & 32 described as ``rose'' & Rejected \\
Unit & ratio & none & Accepted: ratio and a bare number are the same \\
Unit & bare number & ``x'' (times) & Rejected \\
Unit & present & left out & Rejected \\
Period & 2020 & 2020-02-19 & Accepted: more detail inside the same period \\
Period & 2025-Q3 & 2025-08 & Accepted \\
Period & 2020 & 2021-02-19 & Rejected: detail outside the period \\
Period & 2001-2002 & 2001 & Rejected: narrower than the span \\
Period & 2025-Q3 & 2025 & Rejected; accepted only in the period-ignored rescoring (Figure 4) \\
Period & FY2025-Q3 & 2025 & Rejected: fiscal and calendar years are never swapped \\
Period & none printed & 2025 & Rejected: invented period \\
Period & none printed & blank & Accepted \\
Qualifier & approximate & exact & Rejected \\
Claim type & forecast & actual & Rejected \\
One-to-one & two identical reference records & one answer & One record matched, one missed \\
Two populations & adults 65 and teens 65 & two answers with the right descriptions & Both matched \\
\bottomrule
\end{tabularx}
\end{table}

\end{document}